\documentclass[sigplan,10pt,nonacm,natbib=false]{acmart}
\setcopyright{none}
\usepackage[datamodel=acmdatamodel,style=acmnumeric,backend=biber]{biblatex}
\usepackage[utf8]{inputenc}
\usepackage[T1]{fontenc}
\usepackage{mathpartir}
\usepackage{booktabs}
\usepackage{tikz}
\usetikzlibrary{arrows.meta, decorations.pathmorphing}
\usepackage{cleveref}

\usepackage{listings}
\lstdefinelanguage{Coq}{
  morekeywords={
    Section, Variable, Variables, Hypothesis, Hypotheses, Parameter,
    Parameters, Axiom, Axioms, Lemma, Theorem, Example, Corollary,
    Proposition, Definition, Fixpoint, CoFixpoint, Record, Inductive,
    CoInductive, Structure, Class, Instance, Program, Let, Eval, Check,
    Goal, Proof, Qed, Defined, Admit, Admitted, Abort, Require, Import,
    Module, End, Type, Prop, forall, exists, fun, match, with, end, as,
    return, if, then, else, apply, exact, rewrite, split
  },
  sensitive=true,
  morecomment=[n]{(*}{*)},
  morestring=[b]",
}

\usepackage{seqsplit}
\usepackage{xspace}

\DeclareRobustCommand{\identref}[1]{\texttt{\seqsplit{#1}}}
\DeclareRobustCommand{\pathref}[1]{\texttt{\seqsplit{#1}}}%

\newcommand{\rocq}{Rocq}

\newcommand{\ei}{\textit{E.I.}\xspace}

\begin{document}

\title{Beyond Reduction: Formalizing Undecidability Via Effective Inseparability}

\author{Jeremy Stratton-Smith}
\email{js5211@rit.edu}
\affiliation{
  \department{Department of Computing \& Information Sciences}
  \institution{Rochester Institute of Technology}
  \city{Rochester}
  \state{NY}
  \country{USA}
}

\author{Arthur Azevedo de Amorim}
\email{aaa@rit.edu}
\affiliation{
  \department{Department of Computing \& Information Sciences}
  \institution{Rochester Institute of Technology}
  \city{Rochester}
  \state{NY}
  \country{USA}
}

\begin{abstract}
  Proving the undecidability of a problem is often most easily accomplished by the method of reduction: provide a computable translation from a known undecidable problem into the one of interest. Some problems resist proof by this traditional technique and allow much cleaner proof by the technique of effective inseparability. We contribute a formalization of this theory to two sibling Rocq computability libraries, including two results due to Myhill and Smullyan from the 1950's and 60's showing that each of any pair of effectively inseparable sets are $\Sigma^0_1$-complete.

  As a case study, we apply our development to a recent undecidability result
  from the theory of Kleene algebra: adding commutativity equations on variables
  causes term equality to become undecidable. This application demonstrates the
  utility of this new interface and provides a template for similar proofs in
  other domains.
\end{abstract}




\maketitle

\section{Introduction}
\label{sec:intro}

Most undecidability proofs work by \emph{reduction}: to show that a problem $P$
is undecidable, it suffices to exhibit a computable translation $f$ from some
known undecidable problem $Q$.  If $P$ were decidable, we could use $f$ to build
a decider for $Q$, thus contradicting its undecidability.  This argument works
provided that the reduction $f$ is \emph{sound} ($x \in Q$ implies $f(x) \in P$)
and \emph{complete} ($x \notin Q$ implies $f(x) \notin P$).  For example,
consider the acceptance problem for Turing machines, defined as the set of pairs
$(M,x)$ consisting of a machine $M$ that accepts an input $x$.  We can show
undecidability by reduction from the halting problem $H$: given a pair $(M,x)$,
construct $M'$ that simulates $M$ on $x$ and accepts when $M$ reaches \emph{any}
halting state, accepting or rejecting.

\begin{figure}[t]
\centering
\begin{tikzpicture}[every node/.style={font=\small}]
  \begin{scope}
    \clip (0,0) circle (1.3);
    \fill[blue!12] (-1.3,0) rectangle (1.3,1.3);
    \fill[orange!15] (-1.3,-1.3) rectangle (1.3,0);
  \end{scope}
  \draw (0,0) circle (1.3);
  \draw (-1.3,0) -- (1.3,0);
  \node at (-.5,0.5) {$J$};
  \node at (-.5,-0.65) {$\neg J$};

  \draw[decorate, decoration={random steps, segment length=2pt, amplitude=0.4pt},
        thick, green!45!black, fill=green, fill opacity=0.3] (0.15,0.62) ellipse (0.3 and 0.15);

  \begin{scope}
    \clip (5.2,0) circle (1.3);
    \fill[blue!12] (3.9,0) rectangle (6.5,1.3);
    \fill[orange!15] (3.9,-1.3) rectangle (6.5,0);
  \end{scope}
  \draw (5.2,0) circle (1.3);
  \draw (3.9,0) -- (6.5,0);
  \node at (5.2,0.65) {$H$};
  \node at (5.2,-0.65) {$\neg H$};

  \draw[-{Stealth}] (3.9,0.55) -- (0.1,0.6) node[midway, above] {$f$};

  \draw[decorate, decoration={random steps, segment length=2pt, amplitude=0.4pt},
        dash pattern=on 1.5pt off 1.5pt, thick, red!70!black, fill=red, fill opacity=0.25] (0.15,0) ellipse (0.45 and 0.3);

  \draw[-{Stealth}] (4.75,-1.05) .. controls (2.8,-1.55) and (1.2,-0.8) .. (0.15,-0.05)
    node[midway, below] {$f$};
\end{tikzpicture}
\caption{Failure of completeness in a reduction proof: even if $f(M,x) \in J$,
  we cannot guarantee that $(M,x) \in H$.}
\label{fig:reduction-failure}
\end{figure}
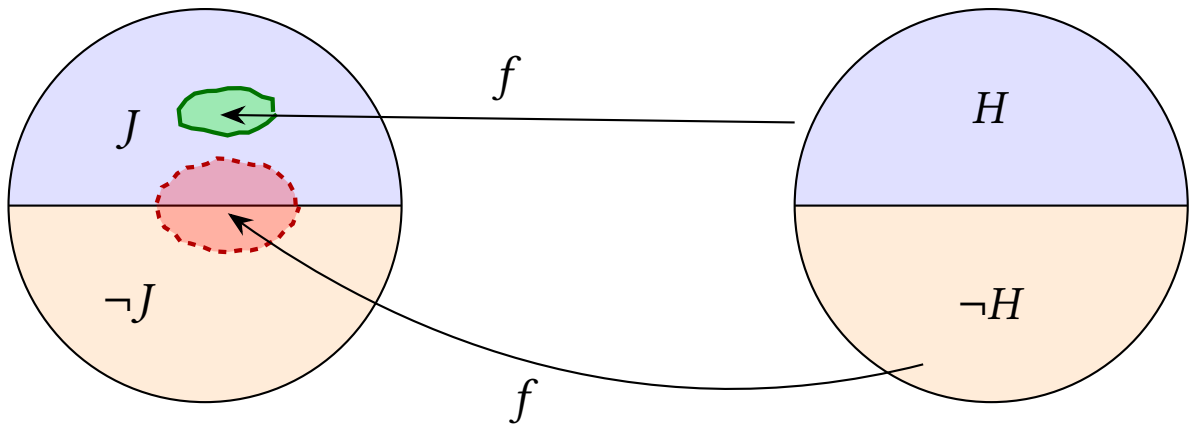

While reduction pervades computability theory, it can be challenging to apply in
some situations.  Consider the following variant of the acceptance problem: the
set $J$ of pairs $(M,x)$ such that some formal system (e.g., set theory) proves
that $M$ \emph{does not} reach a rejecting state when run on $x$.  A naive
strategy to prove that $J$ is undecidable is to reuse the above reduction from
$H$.  This reduction is sound because, given $(M,x) \in H$, we can build a proof
that $M'$ does not reject $x$ by enumerating all configurations traversed by the
machine and noting that the final configuration is not rejecting.  Completeness,
however, seems daunting, because if $(M,x) \notin H$ (that is, if $M$ diverges),
this could happen in a way that is regular enough to be captured by the formal
system at hand---for example, perhaps $M$ reaches a configuration that loops to
itself.  It is conceivable that $(M',x) \in J$ in this case, which would break
completeness (cf. \Cref{fig:reduction-failure}).

One alternative is to prove undecidability by \emph{diagonalization}. Suppose
that a decider $D$ for $J$ exists.  Construct a machine $D$ that, when given
$x$, runs $D$ on $(x,x)$ and flips its result.  By adapting the proof of
undecidability for $H$, we can show that (1) if $D$ accepts $(M,M)$, then $M$
rejects $M$, hence $(M,M) \notin J$; and (2) if $D$ rejects $(M,M)$, then $M$
accepts $M$, hence $(M,M) \in J$.  In both cases, we contradict the assumption
that $D$ is a decider for $J$.

Diagonalization suffices for undecidability, but it misses something compared to
a traditional reduction proof: $\Sigma^0_1$-completeness.  A set is
$\Sigma^0_1$-complete if it is recursively enumerable and equivalent, via
reduction, to the halting problem.  Because reductions can be composed, any
reduction from a $\Sigma^0_1$-complete set to a recursively enumerable set
yields another $\Sigma^0_1$-complete set.  Any $\Sigma^0_1$-complete set is
undecidable, but the converse is not true.  \emph{Effective inseparability} is a
refinement of diagonalization that allows us to prove that a set is
undecidable in addition to being $\Sigma^0_1$-complete without constructing an
explicit reduction.  Roughly speaking, while diagonalization merely derives a
contradiction from the existence of a computable separator $D$ between two sets,
effective inseparability\footnote{\ei is used throughout to refer to effective inseparability or effectively inseparable, as context indicates} yields a computable \emph{extractor} that maps any such
$D$ to a code $E(D)$ that causes $D$ to diverge.  For example, the construction
of $M$ from $D$ in the above proof yields such an extractor. A series of seminal
results in computability theory guarantees that any pair of \ei sets is $\Sigma^0_1$-complete~\cite{myhill_creative_1955,
  mayr_productive_2021, smullyan_creativity_1963}.

Formalizing this idea, though, runs into a gap with three separate parts.
Rocq's synthetic computability library~\cite{forster_computability_2021}
(\pathref{coq-synthetic-computability}, \emph{the computability library}
throughout) had no definition of \ei, nor the classical
results tying it to completeness. Neither it nor Rocq's undecidability
library~\cite{forster_library_2020} (\pathref{coq-library-undecidability},
\emph{the undecidability library}) had any concrete pair of sets already
known to be effectively inseparable. And neither offered a way to connect
either piece to a genuine model of computation, the step that turns an
abstract argument into an actual proof about a real problem.

This paper closes that gap. We formalize effective inseparability,
together with the classical chain connecting it to full
$\Sigma^0_1$-completeness, generically, over an arbitrary numbering. Building
an actual pair of \ei sets needs nothing more than the
same self-reference already used above, and only has to happen once:
realized as an ordinary lambda term, in Rocq's own untyped lambda calculus,
that pair compiles into any other model already connected to it by a
reduction chain, rather than being rebuilt by hand for each new target. And
connecting either piece to a genuine model of computation, it turns out,
needs only one real assumption: a Church's-Thesis-style axiom, asserting that
every total function between natural numbers is computable within that
model. A second ingredient, a currying (S-M-N) theorem letting one program
specialize into another, is also needed, but for Rocq's own lambda calculus
it comes for free, proved rather than assumed, no extra axiom required. The outcome is a reusable interface: given a witness that two enumerable sets are \ei, the
interface produces $\Sigma^0_1$-completeness, hence undecidability,
for whatever problem the witness was built for, with no further
computability-theoretic argument required.
We contribute this interface, together with a companion recipe for instantiating it
against a concrete model of computation via Church's Thesis and the S-M-N
theorem, in separate pieces to the computability library and the undecidability library;
neither had this machinery before, and this project adds it to both
(Sections~\ref{sec:absei} and~\ref{sec:concei}).

To demonstrate that our formalization goes beyond the classical effectively enumerable sets,
we contribute a novel formalization of recent undecidability result:
undecidability of Kleene algebra (KA) with commutativity conditions. Axiomatized by
Kozen~\cite{kozen_kleene_1990, kozen_completeness_1991}, KA gives a
mathematically rigorous algebraic account of regular languages, and has
since been used as a basis for equational reasoning about programs in a
wide variety of settings: networked
systems~\cite{anderson_netkat_2014}, concurrency~\cite{hoare_concurrent_2009}, and program
schematology~\cite{kozen_kleene_1997}, among others. Central to all of
these applications is that KA's equational theory is \emph{decidable}:
two KA terms denote the same semantic interpretation iff a syntactic
equality proof exists, checked automatically by reducing to
finite-automaton equivalence. A natural way to make such reasoning more
expressive is to let certain pairs of atomic terms \emph{commute},
declaring $e_1 \cdot e_2 = e_2 \cdot e_1$ for atomic terms $e_1, e_2$ --
the situation that arises when modeling concurrency algebraically, e.g.\
two atomic actions $a$ and $b$ a scheduler is free to interleave, which
should be interchangeable without changing a program's overall meaning
since neither shares state with the other. For decades it was open
whether adding such commutativity hypotheses to Kleene algebra
preserves decidability, outside the $*$-continuous-restricted case
Kozen already settled by an ordinary reduction,
no diagonalization needed (Section~\ref{sec:relwork}). In 2023 and
2024, two independent results answered the general question
negatively: Kuznetsov~\cite{kuznetsov_complexity_2023} and Azevedo de
Amorim, Zhang, and Gaboardi~\cite{azevedo_de_amorim_kleene_2025} (AAZG) both
showed that the equational theory of Kleene algebra with commutativity
conditions is undecidable, in fact $\Sigma^0_1$-complete. The latter
result is in fact stronger: it holds for \emph{pre-Kleene algebras}
(Section~\ref{sec:background:preka}), which drop the induction axioms that Kleene algebra normally imposes on
the star operation, so no appeal to induction of the $*$ operation is needed anywhere in the argument.
The AAZG paper shows that we can view a particular inequality on pre-KA
as a logical language to express proofs about non-rejection of two counter machine inputs.
The proof, which hinges on \ei, is a variant of that for $J$ in that the KA-term inequality soundly captures a halting run but has no clean converse for a diverging one.
This is what makes the case study a meaningful test of the
interface, rather than a contrived one: KA-with-commutativity is an
applied equational theory, not itself a computability-theoretic
problem, and its need for effective inseparability is a property of
AAZG's own result (and backed by Kuznetsov's result \cite{kuznetsov_complexity_2023}), not a choice we made to showcase the technique.
Once the machine-level encoding is in place, undecidability and
$\Sigma^0_1$-completeness follow from the interface directly, with no
fresh diagonalization argument and no re-derivation of machine
universality: evidence that the interface reaches genuinely new
territory.

Concretely, we contribute:
\begin{itemize}
\item \textbf{A reusable \ei interface for Rocq}:
  effectively inseparable sets are each $\Sigma^0_1$-complete,
  formalized constructively over an arbitrary universal numbering of
  enumerable sets. This is the first
  mechanization of \ei in any proof assistant known to the authors
  (Section~\ref{sec:absei}).
\item \textbf{A companion instantiation recipe}:
  given our lambda-calculus-realized \ei witness, reaching a new target model
  needs only compiling that witness through the undecidability library's reduction
  chains (extended with a new link if the target's calling convention
  demands one), rather than constructing an \ei witness natively in that model.
\item \textbf{A formalized $\Sigma^0_1$-completeness result} for the
  equational theory of pre-Kleene algebra with commutativity conditions, relying on one well-established axiom from the computability library and the constructive Markov's Principle.
\end{itemize}

The remainder of this paper is organized as follows.
Section~\ref{sec:absei} presents the reusable \ei
interface itself, model-agnostic throughout. Section~\ref{sec:concei} makes the interface concrete to the lambda calculus with a compiler to the two-counter machine setting. Section~\ref{sec:casestudy} is the KA-with-partial-commutativity case study, formalizing the $\Sigma^0_1$-completeness result for the KA equational theory. Section~\ref{sec:conclusion} surveys
related work, discusses the development's trusted base and limitations,
and concludes. Every named result and definition below is identified
by name alone while Appendix~\ref{app:identifiers} maps each one to its
exact file. An AI usage disclosure can be found in Appendix~\ref{app:ai}.

\section{Effective Inseparability, Abstractly}
\label{sec:absei}

This section formalizes the classical chain from Section~\ref{sec:intro},
\ei implies creativity implies $\Sigma^0_1$-completeness,
generic over an arbitrary numbering of enumerable
sets, with no commitment yet to $\mathsf L$, two-counter machines, or
Kleene algebra. Section~\ref{sec:concei} instantiates it against a
concrete model.

\subsection{Synthetic Computability}
\label{sec:background:synthetic}

Our formalization works in the \emph{synthetic} approach to
computability theory, following the computability
library~\cite{forster_computability_2021}, built on top of the
undecidability library~\cite{forster_library_2020} (Forster et al.'s
Coq Library of Undecidability Proofs).
In this approach, one does not fix a concrete machine model up front;
instead, one works internally to a constructive type theory and
identifies ``computable'' with ``definable as a Gallina function''. This
lets a large body of classical computability theory (Rice's theorem,
the Myhill isomorphism theorem, the existence of Post's simple and
hypersimple predicates) be developed abstractly,
deferring the choice of a concrete machine model to the results
that need one, such as ours (Section~\ref{sec:concei}).

One notion from this framework recurs throughout this paper: a
predicate $p : X \to \mathrm{Prop}$ is \emph{enumerable} if there is a
Gallina function $f : X \to \mathbb N \to \mathrm{bool}$ such that $p\,
x \leftrightarrow \exists n,\, f\, x\, n = \mathrm{true}$. This is the
synthetic stand-in for ``semi-decidable'', where the existentially quantified $n$ represents the ``fuel'' with which $f$ can run steps of computation to arrive at an output. The computability library
bundles a \emph{numbering} of enumerable sets with a proof of its own
completeness, as a single Rocq type it calls \identref{EA} (short for
\emph{Enumerability Axiom}): a distinguished enumerable
relation $W : \mathbb N \to \mathbb N \to \mathrm{Prop}$ together with a
proof that $W$ enumerates \emph{every} enumerable predicate on
$\mathbb N$ up to some index, i.e.\ every enumerable $p$ has a $c$ with
$p\, x \leftrightarrow W\, c\, x$ for all $x$. Intuitively, $c$ is the code of some function computing $p$, and $W$ is a universal interpreter for such codes.
An \identref{EA} instance carries as much logical weight as a
Church's-Thesis-style existence claim, the computability library
proves the two interderivable, but this development never posits one
separately: \identref{EA\_L} is built, as ordinary Rocq data, entirely
from $\mathit{CT}_{\mathsf L}$ (already counted as a hypothesis)
together with an S-M-N fact that costs no further axiom, so it adds
nothing to the development's trusted base beyond $\mathit{CT}_{\mathsf
L}$ itself.
Section~\ref{sec:absei}
develops everything relative to an arbitrary such instance, never a
concrete numbering, so the interface transfers unchanged to whatever
model of computation eventually supplies one.

The synthetic computability
library~\cite{forster_computability_2021} already formalized \emph{productive} sets (an enumerable-complement
predicate that a computable function can always extend past any
candidate enumerable subset), but not the notion of creative sets described in the next section. Our work contributes the formalization of creative sets
together with both directions of Myhill's theorem \footnote{Different from Myhill's isomorphism theorem: two sets mutually one-one reducible to each other admit a computable isomorphism, which is already formalized in the synthetic computability library.}
(\identref{m\_complete\_to\_creative}, the easy direction via a
productivity-transport argument, and \identref{creative\_to\_m\_complete},
the harder direction, via Kleene's Uniform Recursion
Theorem~\cite{myhill_creative_1955,mayr_productive_2021}).
Connecting \ei itself to creativity, closing the first link of the
chain, was added separately. The fully
generic packaging of the whole chain, stated over an arbitrary
predicate, is presented in Section~\ref{sec:interface:package}.

\subsection{Effective Inseparability and Creative Sets}
\label{sec:background:effinsep}

Two disjoint enumerable predicates $p, q$ are \emph{effectively
inseparable} if there is a computable function that, given semi-decider
indices for \emph{any} enumerable $p' \supseteq p$ and $q' \supseteq q$
with $p' \cap q' = \emptyset$, produces a witness lying in neither $p'$
nor $q'$; informally, no computable separator can ever be built, and
moreover a single algorithm can always exhibit \emph{why} any such attempted
separator fails. This is a strictly stronger property than ``$p$ and
$q$ are not computably separable.'' Formally this is the following:
\begin{lstlisting}
Definition eff_insep_shape (W : nat (*@$\rightarrow$@*) nat (*@$\rightarrow$@*) Prop)
          (A B : nat (*@$\rightarrow$@*) Prop) : Prop :=
  enumerable A (*@$\wedge$@*) enumerable B (*@$\wedge$@*)
  ((*@$\forall$@*) x, A x (*@$\rightarrow$@*) ~ B x) (*@$\wedge$@*)
  (*@$\exists$@*) f : nat (*@$\rightarrow$@*) nat (*@$\rightarrow$@*) part nat,
    (*@$\forall$@*) i j,
    ((*@$\forall$@*) x, A x (*@$\rightarrow$@*) W i x) (*@$\rightarrow$@*)
    ((*@$\forall$@*) x, B x (*@$\rightarrow$@*) W j x) (*@$\rightarrow$@*)
    ((*@$\forall$@*) x, W i x (*@$\rightarrow$@*) ~ W j x) (*@$\rightarrow$@*)
    (*@$\exists$@*) k, hasvalue (f i j) k (*@$\wedge$@*) ~ W i k (*@$\wedge$@*) ~ W j k.
\end{lstlisting}

An enumerable predicate $p$ is \emph{creative} if its complement is
\emph{productive}: there is a computable function $f$ such that,
whenever an enumerable $W\, c$ is contained in $\mathrm{compl}\, p$,
$f\, c$ produces a fresh witness also in $\mathrm{compl}\, p$ but not in
$W\, c$. Section~\ref{sec:interface:myhill} formalizes the two classical
results connecting these notions to $\Sigma^0_1$-completeness, due to
Myhill~\cite{myhill_creative_1955} and
Smullyan~\cite{smullyan_creativity_1963}: chained together, they turn a
single \ei pair into a $\Sigma^0_1$-completeness result for an arbitrary
problem sandwiched between them.

\subsection{Creative Sets and Myhill's Theorem}
\label{sec:interface:myhill}

Relative to a fixed \identref{EA} instance (Section~\ref{sec:background:synthetic}) and its enumerator $W$,
productivity and creativity are:
\begin{lstlisting}
Definition productive (p : nat (*@$\rightarrow$@*) Prop) :=
  (*@$\exists$@*) f : nat (*@$\rightarrow$@*) nat, (*@$\forall$@*) c,
    ((*@$\forall$@*) x, W c x (*@$\rightarrow$@*) p x) (*@$\rightarrow$@*) p (f c) (*@$\wedge$@*) ~ W c (f c).
\end{lstlisting}
\begin{lstlisting}
Definition creative (p : nat (*@$\rightarrow$@*) Prop) :=
  enumerable p (*@$\wedge$@*) productive (compl p).
\end{lstlisting}
\identref{productive} says $f$ can always turn a proof that some
enumerable set $W\,c$ sits inside $p$ into a fresh witness that is
itself in $p$ but outside $W\,c$: no enumerable subset of $p$ ever
exhausts it. \identref{creative} asks this of $p$'s complement while $p$
itself stays enumerable. The easy half of Myhill's theorem transports
productivity along a many-one reduction from the canonical creative set
$K_0$ (the self-halting problem, easily shown productive):
\begin{lstlisting}
Theorem m_complete_to_creative p :
  enumerable p (*@$\rightarrow$@*) m-complete p (*@$\rightarrow$@*) creative p.
\end{lstlisting}
The harder half, Myhill's 1955 theorem, is also formalized in this project:
\begin{lstlisting}
Theorem creative_to_m_complete A :
  creative A (*@$\rightarrow$@*) m-complete A.
\end{lstlisting}
The construction fixes a productivity function $q$ for $A$'s complement,
then, for an arbitrary enumerable $B$, builds, via Kleene's Uniform
Recursion Theorem, a family of enumerable sets $W\,(h\,y)$ that is
$\{q\,(h\,y)\}$ when $y \in B$ and empty otherwise; $q$'s productivity
then forces $q\,(h\,y) \in A$ exactly when $y \in B$, giving $\lambda y.
\,q\,(h\,y)$ as the many-one reduction witnessing $B \leq_m A$. Since
$B$ was arbitrary, $A$ is $\Sigma^0_1$-complete. Closing the remaining
link, Smullyan's refinement~\cite{smullyan_creativity_1963} shows that \ei of a pair directly gives creativity of
one of them:
\begin{lstlisting}
Theorem eff_insep_to_creative (A B : nat (*@$\rightarrow$@*) Prop) :
  eff_insep A B (*@$\rightarrow$@*) creative A.
\end{lstlisting}
by dovetailing the two sets' semi-deciders and applying $A$'s own
\ei witness to the resulting enumerable superset
of $A$.\footnote{Here and in \identref{creative\_to\_m\_complete} above,
  $A$ (and, in \identref{eff\_insep\_to\_creative}, $B$) are arbitrary
  bound predicate names, not the specific self-halting sets $A$, $B$
  from Section~\ref{sec:intro}'s worked example.} \ei is symmetric in
its two arguments, $\mathit{eff\_insep}\,A\,B \leftrightarrow
\mathit{eff\_insep}\,B\,A$
(\identref{eff\_insep\_shape\_symmetric}),
obtained by swapping the witness function's two argument positions;
\identref{eff\_insep\_to\_creative} therefore already gives creativity
of $B$ as well, applied to the swapped pair, and states only $A$
because that is all Smullyan's original argument needs downstream.
Composing \identref{eff\_insep\_to\_creative} with
\identref{creative\_to\_m\_complete} is the whole interface: a witness of
\ei for a pair of enumerable sets yields
$\Sigma^0_1$-completeness of one of them, with no further
computability-theoretic argument.

Formalizing this theorem requires one subtlety in that it relies on a semi-classical reasoning principle: Markov's principle, which is established in the synthetic computability library to be equivalent to every $\Sigma^0_1$-complete enumerable set being stable
(double-negation-closed).
Staying constructive here, rather than
reaching for the excluded middle, keeps the interface usable inside any
Rocq development that itself avoids it, and names the one
necessary non-constructive ingredient explicitly rather than baking it
silently into the ambient logic; neither
\identref{eff\_insep\_to\_creative} nor
\identref{creative\_to\_m\_complete} shows $\mathit{MP}$ in the
statements above because both are proved inside a section that fixes
it as an ambient hypothesis, discharged as an ordinary leading argument
once the section closes.

\section{Effective Inseparability, Concretely}
\label{sec:concei}

Section~\ref{sec:absei}'s chain is a fact about numberings in the
abstract: given any numbering, and a pair of
effectively inseparable sets relative to it, the chain returns
$\Sigma^0_1$-completeness. Section~\ref{sec:interface:myhill} goes
further, supplying a generic recipe for building such a pair in the
first place, also parametrized by an arbitrary numbering. What this
does not supply is the numbering itself, or two further facts about
it. A numbering needs a proof that it is complete (every enumerable
set has an index) before it is usable as an \identref{EA} instance.
Building the generic recipe's own pair also needs a way to
fold two indices together into a new index that dovetails the
two originals against each other, an S-M-N-style fact about the
underlying model, which is not provided by completeness.
Finally, to tie the instantiated sets to a real problem needs an
encoding of the chosen model into that problem's own terms.
This section supplies the
first two, for the term-language model $\mathsf L$, which the computability
library already provides an evaluator for, then ports the resulting
pair through a compiler chain into a two-counter machine (MM2), the
concrete model the case study (Section~\ref{sec:casestudy}) needs.
Section~\ref{sec:casestudy} supplies the third, for Kleene algebra.

\subsection{From a Concrete Model to an \texttt{EA} Instance}
\label{sec:interface:recipe}

Section~\ref{sec:interface:myhill} above is stated relative to an
arbitrary \identref{EA} instance (Section~\ref{sec:background:synthetic}),
so applying it to a concrete model of computation needs one further
step: building an \identref{EA} instance for that model. For
$\mathsf L$, we build one, \identref{EA\_L}, at the cost of one axiom,
Church's Thesis restricted to $\mathsf L$ ($\mathit{CT}_{\mathsf L}$):
the statement that every (total) function $\mathbb N \to \mathbb N$ is
$\mathsf L$-computable. $\mathit{CT}_{\mathsf L}$ is not itself
new work, it is a standing hypothesis this development accepts and
names explicitly. What this project adds is the construction of
\identref{EA\_L} from it, which needs a
\emph{uniform}, family-indexed version of ``every enumerable set has an
index'', which is what an S-M-N (currying) theorem provides.
Such a theorem, for $\mathsf L$'s step-indexed interpreter
$T_{\mathsf L}$, already existed in the computability library (\identref{SMN\_for~T\_L}).
This is the general recipe, not specific to $\mathsf L$: any model of
computation with its own S-M-N theorem and a Church's-Thesis-style
axiom asserting that every function into that model's numbers is
computable in that model can build an \identref{EA} instance the same
way.

\subsection{Realizing a Concrete Pair in \texorpdfstring{$\mathsf L$}{L}}
\label{sec:keyideas}

An \identref{EA} instance alone is not yet an \ei
pair; the interface still needs one concrete pair to start from. The
classical route to a pair for a halting problem is a
\emph{race}: given two candidate machines $i, j$ promised to
semi-decide disjoint sets, build a machine $\eta(i,j)$ that runs both
in parallel (by dovetailing) and reports which halts first. A
computable separator could decide $\eta(i,j)$'s output in advance,
which lets a fixed-point argument construct an instance on which the
separator's own prediction is guaranteed wrong. Concretely, writing
$\mathit{semidec\_of}$ for a candidate's halting semi-decider at a
given step budget, a race between candidates \texttt i, \texttt j on
diagonal input \texttt y searches for the least \texttt n at which
\[
  \mathit{race}(i,j,y,n) \triangleq \mathit{semidec\_of}(i,\langle y,y\rangle,n) \lor \mathit{semidec\_of}(j,\langle y,y\rangle,n)
\]
turns true, and reports whether $\mathit{semidec\_of}(i,\langle
y,y\rangle,n)$ itself holds at that step; this is exactly $\eta(i,j)$,
sketched here at raw-index level for exposition.

Realizing this pair for a target model of computation can be done two
ways: hand-build a bespoke program for $\eta$ natively in that model,
or realize the race once in $\mathsf L$ and compile it
into the target through the undecidability library's existing
reduction chain (extended by one new output-preserving link this
project contributes, Section~\ref{sec:effinsep:compiler}). We tried
the first route against this project's own MM2 target and hit a
real obstruction: the compiled program\footnote{As
formalized in the undecidability library, an MM2 program is a list of instructions
over two registers, each incrementing a register or
testing-and-decrementing it (jumping on zero); its halting problem is
already undecidable in that library, via a reduction chain through
FRACTRAN and other intermediate models.} needs its whole input
pre-packed as a single Gödel-coded register value, and while the
race's fixed indices $i,j$ splice in easily, the live diagonal input
$y$ arrives raw at MM2 runtime, so instantiating $\eta$ needs an MM2
subroutine that computes a Gödel-coded exponent from a raw register
value in place. MM2's only test (decrement-and-jump-on-zero) destroys
a register's value on read, so this needs a counter, an accumulator,
and a scratch register live at once, one more register than MM2 has.
Minsky's own universality
theorem~\cite{minsky_computation_1967} and its later
sharpening~\cite{gregusova_small_1979} both sidestep this by
assuming the input arrives already Gödel-encoded; we could not find a
standard presentation of ``two-counter machines are Turing-complete''
that constructs the raw-to-encoded step itself, so this is a caution
specific to native, per-target-model race construction rather than a
gap on our end.

The second route avoids this problem, and is what the
interface uses: realize the race once, over fixed enumerable
sets $A_0^{\mathsf L}, B_1^{\mathsf L}$ (the $\mathsf L$-level analogue
of the diagonal pair $A, B$ from Section~\ref{sec:intro}: the
self-applying $\mathsf L$-terms that evaluate to $1$ and to $0$
respectively, one level down from raw indices, the same shift
\identref{raceBitOn}/\identref{winnerBitOn} above already make), as a
uniform term already covering every program index at once, so no
per-instance choice is ever needed to extract a witness, and
compile $\mathsf L$'s own step-indexed interpreter $T_{\mathsf L}$
through the same reduction chain instead of a hand-built race. Whether
this compiles cleanly into a given target model without further
packing difficulty is a property of that target's own calling
convention, which may need some custom patching for a new target model.

\subsection{The Interface, Packaged}
\label{sec:interface:package}

Composing Sections~\ref{sec:interface:myhill}
and~\ref{sec:interface:recipe} for $\mathsf L$ specifically, and
leaving the target predicate $P$ abstract, gives the interface in the form
the case study (Section~\ref{sec:casestudy}) below consumes it.
Here \identref{eff\_insep\_shape} generalizes \identref{eff\_insep}
(Section~\ref{sec:background:effinsep}) with an explicit numbering
parameter, so it can be stated relative to $\mathsf L$'s own $W_{\mathsf
L}$ (via \identref{CT\_L}) rather than only the ambient \identref{EA} instance's numbering:
\begin{lstlisting}
Theorem creative_of_eff_insep_shape (P:nat(*@$\rightarrow$@*)Prop) :
  CT_L (*@$\rightarrow$@*) MP (*@$\rightarrow$@*) eff_insep_shape W_L P B1_L
    (*@$\rightarrow$@*) creative P.
Theorem m_complete_of_eff_insep_shape (P:nat(*@$\rightarrow$@*)Prop) :
  CT_L (*@$\rightarrow$@*) MP (*@$\rightarrow$@*) eff_insep_shape W_L P B1_L
    (*@$\rightarrow$@*) m-complete P.
\end{lstlisting}

The target predicate $P$ is an arbitrary \identref{Prop} family: nothing
about Kleene algebra, two-counter machines, or this paper's own
encoding appears in its statement. This means that the
only work left to a caller, including the case study below, is
producing an \identref{eff\_insep\_shape} witness relating their own
predicate $P$ to $\mathsf L$'s fixed set $B1_L$; everything downstream
of that witness is free. Section~\ref{sec:effinsep:k} builds
this witness for the KA-with-commutativity case.

Building the witness the packaged interface above needs means constructing it directly at the level of two-counter
machines: an output-preserving FRACTRAN-to-MM2 compiler, one
missing link in the undecidability library's own reduction chain
(Section~\ref{sec:effinsep:compiler}), and a bridge from $\mathsf L$'s
own step-indexed interpreter down to that compiler and on into
the case study's exact halting convention
(Sections~\ref{sec:effinsep:tluniform} and~\ref{sec:effinsep:tl}).
Section~\ref{sec:casestudy} picks up from there, assembling
the KA-term-level set $K$ and closing both \ei and, applying the
interface, $\Sigma^0_1$-completeness.

\subsection{Extraction, \texorpdfstring{$\mathsf L$}{L}, and \texttt{MM2\_computable}}
\label{sec:background:extraction}

Two further primitives recur constantly in Section~\ref{sec:keyideas}
above and Section~\ref{sec:casestudy} below. \emph{Extractability} is a typeclass, from
the undecidability library's own extraction machinery, indexed by
a simple type discipline \identref{TT} over $\mathbb N$ and
function types built from it:
\begin{lstlisting}
Class computable X {ty : TT X} (x : X) := {
  ext : extracted x;
  extCorrect : computes ty x ext;
}.
\end{lstlisting}
a value \texttt x is \identref{computable} exactly when it comes packaged
with a closed $\mathsf L$-term \identref{ext} together with a proof
that \identref{ext} \emph{computes} \texttt x at type \identref{ty}, unfolding
recursively at function types; this is what
Section~\ref{sec:keyideas} above means by ``$\mathsf L$-extractable.'' Two
relational notions are built directly on top of it: \identref{L\_computable\_closed},
already the undecidability library's own, and
\identref{MM2\_computable}, which this project establishes:
\begin{lstlisting}
Definition L_computable_closed {k} (R : Vector.t nat k (*@$\rightarrow$@*) nat (*@$\rightarrow$@*) Prop) :=
  (*@$\exists$@*) s, closed s (*@$\wedge$@*) (*@$\forall$@*) v : Vector.t nat k,
    ((*@$\forall$@*) m, R v m (*@$\leftrightarrow$@*) L.eval (
       Vector.fold_left (fun s n (*@$\Rightarrow$@*) L.app s (nat_enc n)) s v)
       (nat_enc m)) (*@$\wedge$@*)
    ((*@$\forall$@*) o, L.eval (
       Vector.fold_left (fun s n (*@$\Rightarrow$@*) L.app s (nat_enc n)) s v) o (*@$\rightarrow$@*)
       (*@$\exists$@*) m, o = nat_enc m).
\end{lstlisting}
\begin{lstlisting}
Definition MM2_computable {k} (R : Vector.t nat k (*@$\rightarrow$@*) nat (*@$\rightarrow$@*) Prop) :=
  (*@$\exists$@*) P : list mm2_instr, (*@$\forall$@*) v m,
    R v m (*@$\leftrightarrow$@*) (*@$\exists$@*) i b,
      P // (1, (ps 1 * enc 2 v, 0)) (*@$\twoheadrightarrow$@*) (i, (b, 0))
      (*@$\wedge$@*) mm2_stop P (i, (b, 0))
      (*@$\wedge$@*) divides (qs 1 ^ m) b
      (*@$\wedge$@*) ~ divides (qs 1 ^ (S m)) b.
\end{lstlisting}
\identref{L\_computable\_closed} says $R$ is the graph (i.e. mapping) of a single closed
$\lambda$-term applied to its $k$ arguments under a fixed numeral
encoding. \identref{MM2\_computable} says the same thing one level down:
$R$'s $k$ inputs are packed as prime-power exponents of a single
register value, program \texttt P must halt on that input, and the
output \texttt m is read back off the \emph{other} register as the
exact power of a second fixed prime dividing the final value.
Section~\ref{sec:effinsep:compiler} below's bridge proves \identref{L\_computable\_closed}
implies \mbox{\identref{MM2\_computable}} for every relation $R$, i.e.
this packing discipline can always be discharged by a
uniformly constructed two counter machine program.

There was, however, no formalized notion of being
computable in the MM2 model prior to this project, so we established the above
definition and proved that it follows from \identref{FRACTRAN\_computable},
which is itself part of a complete chain of equivalence among
computability definitions in all of the models formalized in the undecidability library.
Our \ei result (Section~\ref{sec:casestudy}) reuses several links of that chain in the
\emph{opposite} direction, reducing a relation realized in $\mathsf L$
\emph{into} an MM2 program, a deliberate departure from AAZG's work, which defines two-counter machines abstractly, as its own
self-contained object. This departure lets Section~\ref{sec:effinsep:compiler} plug
directly into that library's reduction chain with no separate
translation layer.

\subsection{The FRACTRAN-to-MM2 compiler}
\label{sec:effinsep:compiler}

The one new link in Section~\ref{sec:keyideas}'s reduction
chain composes two theorems, each
closing a different gap between the library's existing
\emph{termination-only} reductions and the \emph{output-preserving} one
this development needs. The first,
\identref{fractran\_computable\_to\_mma2\_computable}, reuses
the library's existing FRACTRAN-to-MMA simulation but additionally
tracks the exact halting register value through it, via a small
number-theoretic fact about prime powers (\identref{not\_div}: if $x
\neq 0$ does not divide $y$, then $x^{m+1}$ does not divide $x^m y$ for
any $m$), which lets an output known to carry multiplicity exactly $m$
of some prime transport across the simulation with that exact
valuation preserved, rather than merely ``at least $m$''. The second,
\identref{mma2\_computable\_to\_mm2\_computable}, transports output one
step further across the library's existing MMA2-to-MM2
register-doubling compiler: its reachability lemma relates the two
machines via a state isomorphism, but an iff-shaped computability
statement additionally needs that isomorphism's own \emph{section}
equation, which we prove locally and combine with a determinism lemma
to pin the two candidate final states down to syntactic, not merely
bisimilar, equality. Composing both theorems with the library's own
five-stage TM-to-BSM-to-MM-to-FRACTRAN chain yields the complete
$\mathsf L$-computable-to-$\mathrm{MM2\_computable}$ bridge
Section~\ref{sec:keyideas}'s successful, $\mathsf L$-compiled route uses. This bridge
theorem is packaged as an existential and does not expose \emph{where}
the compiled program stops, only that it does; Section~\ref{sec:effinsep:tl}
needs the concrete stop position, which is why it re-derives the same
fact with the position pinned rather than reusing this theorem as
packaged.

\subsection{From \texorpdfstring{$T_{\mathsf L}$}{T\_L} to MM2}
\label{sec:effinsep:tluniform}

The computability library provides a pre-existing step-indexed
interpreter $T_{\mathsf L}$ for its own language $\mathsf L$. We denote the predicate
$R_{\mathsf L}(\langle c,x\rangle, m) \triangleq \exists n,\,
T_{\mathsf L}\,c\,x\,n = \mathit{Some}\ m$ for the relation pairing a
coded program-input pair with $T_{\mathsf L}$'s eventual output on it,
if any. As part of this project, we prove, uniformly over $c$ and $x$ at
once, \identref{L\_computable\_closed\_R\_TL}: the whole family
$R_{\mathsf L}$ is a single $\mathsf L$-computable-closed relation,
solved once and for all for $T_{\mathsf L}$ itself rather than per
candidate pair. Composing this with the previous subsection's bridge
(Section~\ref{sec:effinsep:compiler}) gives, for free, that
$R_{\mathsf L}$ is itself $\mathrm{MM2\_computable}$: any concrete pair
realized through $T_{\mathsf L}$ can now be pushed all the way into a
running two-counter machine program, which is this section's
own stated goal (Section~\ref{sec:concei}). The case study
(Section~\ref{sec:casestudy}) is where this fact is put to
work, against its own specific convention
for what counts as an MM2-level KA-term inequality
(Section~\ref{sec:effinsep:tl}).

\section{Case Study: Kleene Algebra with Commutativity Conditions}
\label{sec:casestudy}

In this section, we apply the infrastructure of \Cref{sec:absei,sec:concei} to
the equational theory of Kleene algebra with commutativity
conditions~\cite{kozen_complexity_2002}.  Recent work has showed that, if we
restrict commutativity hypothesis to atomic terms, then checking the validity of
such equations is $\Sigma^0_1$-complete~\cite{azevedo_de_amorim_kleene_2025,
  kuznetsov_complexity_2023}.  We give a brief overview of these results, then
describe our formalization.

\subsection{(Pre-)Kleene Algebra}
\label{sec:background:preka}

A \emph{pre-Kleene algebra} is an algebraic structure that satisfies all of the
equations of a Kleene algebra except the induction laws governing
star. Explicitly, a pre-Kleene algebra is a set $X$ equipped with two binary
operations $+$ and $\cdot$, one unary star operation $(-)^*$, and two constants
$0$ and $1$. This data is subject to the equations
\begin{align*}
      1 \cdot x &= x \cdot 1 = x
    & 0 \cdot x &= x \cdot 0 = 0 \\
      x \cdot (y \cdot z) &= (x \cdot y) \cdot z
    & 0 + x &= x \\
      x + y &= y + x
    & x + (y + z) &= (x + y) + z \\
      x \cdot (y + z) &= x \cdot y + x \cdot z
    & (x + y) \cdot z &= x \cdot z + y \cdot z \\
      x^* &= 1 + x \cdot x^*
\end{align*}
with the induced order $x \leq y \iff y + x = y$.  A \emph{Kleene algebra} is a
pre-Kleene algebra that also satisfies the induction rules
$xy \leq y \Rightarrow x^*y \leq y$ and $yx \leq y \Rightarrow yx^* \leq y$.
Note that, with the addition of these rules, the equation
$x^* = 1 + x \cdot x^*$ becomes redundant, because it can be proved from the
others.

An \emph{equation with commutativity conditions} (or simply ``equation'') is a
formula of the form
$\left(\bigwedge_{i=1}^n x_i \cdot y_i = y_i \cdot x_i\right) \Rightarrow e_1 =
e_2$, where $x_i$ and $y_i$ are variables and $e_1$ and $e_2$ are \emph{terms},
formal expressions involving variables and Kleene algebra operations.  Given a
pre-Kleene algebra $X$, we can extend any valuation on $X$ (a mapping $\eta$
from variables to elements of $X$) to such equations the standard way, by
interpreting each symbolic operation using its counterpart in $X$.  We say that
an equation is \emph{valid} if it holds under for any valuation $\eta$ on any
pre-Kleene algebra $X$.  By standard universal algebra arguments, to check
validity, it suffices to check if $e_1 = e_2$ can be proved simply by combining
the assumed commutativity conditions with the pre-Kleene algebra axioms.

Our formalization contains a hierarchy of algebraic theories following the
class/mixin approach popularized by the Mathematical Components
library~\cite{mahboubi_mathematical_2022}, where each structure is defined as a
record that bundles several mixins. For example, pre-Kleene algebras are
formalized as follows:
\begin{lstlisting}
Structure pre_ka : Type := PreKA' {
  pre_ka_car :> Type;
  (*@$\dots$@*)
  pre_ka_setoid_mixin : Equivalence ((*@$\equiv$@*)@{pre_ka_car});
  pre_ka_monoid_mixin : MonoidMixin pre_ka_car;
  pre_ka_semi_lattice_mixin : SemiLatticeMixin pre_ka_car;
  pre_ka_mixin : PreKAMixin pre_ka_car;
}.
\end{lstlisting}

The \identref{MonoidMixin} describes the product operation of the algebra; the
\identref{SemiLatticeMixin} describes the semi-lattice structure of the union
operation of the algebra; and the \identref{PreKAMixin} provides the star
operation and describes how all these pieces interact.  We also include
definitions of standalone \identref{monoid}, \identref{semi\_lattice}, and
\identref{setoid} structures, which allows us to develop their theory in a
modular way.
This design is deliberately inspired by, but independent from, prior
formalizations of Kleene algebra in
\rocq{}~\cite{pous_kleene_2013,braibant_deciding_2012,braibant_efficient_2010},
since those works are built on the induction axioms of Kleene algebra.

We define a type \identref{ka\_term} of pre-Kleene algebra terms that is
parameterized by an arbitrary base type $T$ (which is required to be a monoid). Declaring a pair of atomic
terms commutative needs no bespoke commuting relation: placing one of
the pair in one coordinate of a product monoid $T \times S$ already makes them commute,
for free, since $T \times S$'s multiplication is componentwise. This lets our
formalization reduce a conditional equation, one assuming some atomic
pairs commute, to an ordinary, unconditional equation in
\identref{ka\_term} over a suitably chosen product monoid, rather than
axiomatizing a commuting relation directly the way AAZG's
own commutable-set formulation does. Modeling a two-counter machine's
instructions this way needs an alphabet doubled against itself,
$\Sigma \times \Sigma$, every atomic symbol appearing once ``left'' and once ``right''. Each instruction becomes a small
KA term built from left/right pairs, and the componentwise
commutativity this construction gives for free lets the encoding
``thread'' several instructions' effects through each other even
though the machine executes them in a fixed order as is shown shortly in Section~\ref{sec:cka:worked}.

Every derived operation on \identref{ka\_term} elsewhere in this
development, the language interpretation used to define finite-state
terms (Section~\ref{sec:background:automata}), term size, and the
base-type-changing \identref{ka\_term\_map}, is secretly the same
five-line structural recursion, \identref{ka\_term\_elim}, instantiated
at a different target pre-KA algebra each time.

\subsection{Automata and Representable Relations}
\label{sec:background:automata}

Two more pieces of terminology recur once the proof descends to the
level of concrete encodings (Section~\ref{sec:cka:worked}). A pre-KA term $e$
over an alphabet $T$ is \emph{finite-state} if it is the
interpretation, under the canonical language homomorphism $l$
(Section~\ref{sec:background:preka}), of some finite-state automaton: a
state type together with a designated initial state, a boolean
acceptance predicate, and a transition function, subject to a
derivability equation relating each state's language to the languages
reachable by one further transition step. \emph{Representable
relations} are the corresponding notion one level up, for binary
relations on strings rather than single languages: a relation $R$ on
$T^*$ is representable if the pairs it does \emph{not} relate can be
captured, level by level, by a single bounded pre-KA term built out of
$R$'s ``next-step'' successor sets, so reachability under $R$'s own
reflexive-transitive closure becomes expressible, term-for-term, as a
single pre-KA inequality (AAZG's representability lemmas).
Section~\ref{sec:cka:worked} uses this machinery,
specialized to MM2's step relation, to turn the statement ``the
machine never reaches its zero configuration'' into the single pre-KA
inequality $\mathit{red\_lb}\ s_1 \sqsubseteq \mathit{red\_ub}$ that
Section~\ref{sec:casechain}'s proof chain revolves around.

\subsection{A worked instruction encoding}
\label{sec:cka:worked}

To make Section~\ref{sec:background:preka}'s product-monoid construction
concrete, consider how a single MM2 instruction becomes a pre-KA term.
The core construction below, through Section~\ref{sec:chain:tcb}, lives
in a single file, \pathref{CKAUndec/Encoding.v}, which we call
\emph{the encoding} throughout.
Machine states $q$ and the two counter symbols \identref{mm\_a}/\identref{mm\_b}
share one alphabet \identref{mm\_sym Q}, and every term lives over its
commutable double, represented concretely as pairs of lists \identref{list~(mm\_sym~Q)*list~(mm\_sym~Q)}:
\begin{lstlisting}
Definition sym_l x :=
  Unit ([x], [] : list (mm_sym Q)).
Definition sym_r x :=
  Unit ([] : list (mm_sym Q), [x]).
Definition star_d x := star (Unit ([x], [x])).
\end{lstlisting}
\identref{sym\_l}/\identref{sym\_r} are the left/right singleton injections
into the doubled alphabet, the product-monoid pattern from
Section~\ref{sec:background:preka}; \identref{star\_d}
builds the term denoting arbitrarily many \emph{diagonal} copies of $x$
(copies that sit simultaneously on both sides of the commuting relation),
and it is this diagonal padding that the commuting relation lets
slide freely past unrelated material elsewhere in a larger term. The
increment-\texttt a instruction at state $q$ (successor state
$\mathit{next}(q)$) is then encoded as
\begin{lstlisting}
Definition encode_instr q (i : mm_instr Q) :=
  match i with
  | mm_inc_a =>
      sym_r mm_a (*@$\cdot$@*) star_d mm_a (*@$\cdot$@*) star_d mm_b (*@$\cdot$@*)
      sym_l (mm_q q) (*@$\cdot$@*) sym_r (mm_q (next q))
  | (*@$\dots$@*)
  end.
\end{lstlisting}
read left to right: emit one right-copy of \identref{mm\_a} (the
counter increment, recorded on the alphabet's right side), thread an
arbitrary number of diagonal \texttt a's and \texttt b's through the term
at this point (\identref{star\_d mm\_a}, \identref{star\_d mm\_b}), then close
with a left-copy of the current state label and a right-copy of the
successor label. The two \identref{star\_d} factors are where commutativity
does its real work: they are what let this instruction's own encoding be
\emph{reordered} relative to every other instruction's diagonal padding
elsewhere in a larger machine-run term, so that a single flat pre-KA
term, built as one big join over all instructions,
\[
  \mathtt{transition\_rel} \;=\;
  \bigsqcup\nolimits_{q} \mathit{encode\_instr}\ q\ (\mathit{prog}\ q)
  \cdot \mathit{sym\_l}(q)
\]
can represent \emph{every} interleaving of the machine's strictly sequential run,
without the term itself ever committing
to an order. The two decrement instructions encode analogously, as a
join of a zero-test-and-jump branch and a decrement-and-continue branch,
each guarded by a \identref{sym\_l}/\identref{sym\_r} pair testing which
counter symbol is present. Section~\ref{sec:casechain}'s
soundness/completeness pair
(\identref{mm2\_R\_soundness}\allowbreak/\allowbreak\identref{mm2\_R\_completeness})
is the statement that reachability under \identref{mm2\_step}
coincides with orderings provable from \identref{transition\_rel}.

That soundness/completeness pair is itself stated over two terms,
$\mathit{red\_lb}$ and $\mathit{red\_ub}$, built from
\identref{transition\_rel}'s own reachability via the
representable-relations machinery Section~\ref{sec:background:automata}
already names:
\begin{lstlisting}
Definition red_lb s1 :=
  Unit (1, map Some (mm2_config s1) (*@$\cdot$@*) [None]) (*@$\cdot$@*) star (pad_rel mm2_R).

Definition red_ub :=
  dpseudo_top (*@$\cdot$@*) ka_term_inj2 (pad_lang partially_accepted)
  (*@$\sqcup$@*) repr_rel_rtc_error repr_rel_mm2_R.
\end{lstlisting}
(\identref{mm2\_R} is \identref{transition\_rel} instantiated against
this section's own program $P$). $\mathit{red\_lb}\,s_1$ reads as the
padded starting configuration $s_1$ followed by arbitrarily many
\identref{mm2\_R} steps, via ordinary pre-KA star; $\mathit{red\_ub}$
bounds every not-yet-halted reachable configuration, built from a
\identref{repr\_rel} witness (\identref{repr\_rel\_mm2\_R}) that
\identref{mm2\_R} is itself \emph{representable} in
Section~\ref{sec:background:automata}'s sense. Constructing that
witness, via \identref{bounded\_output\_repr\_rel'}, is the single
largest piece of machinery in this development and is what lets one finite pre-KA
term stand for reachability under arbitrarily many steps. A
\identref{repr\_rel} witness is, at its core, a one-step unfolding
law: for any string in the relation's domain, applying the relation
once is bounded above by an explicit, finite list of successor
strings, computable precisely because \identref{mm2\_R} is
\emph{bounded-output} (boundedly many outputs, each of bounded length,
per input), joined with a fallback term absorbing every other case.
That one-step law has exactly the shape of the pre-KA star axiom
itself (Section~\ref{sec:background:preka}'s $x^* = 1 + x \cdot x^*$),
so closing it under the star operator turns one checked base case
into a term soundly bounding reachability after \emph{any} number of
steps, with no separate induction argument needed at the KA-term
level. Prefix-freeness (Section~\ref{sec:cka:padding}) is what keeps
this list of successors well-defined in the first place, rather than
ambiguous between a string and its own extensions. We omit the
roughly 1500 lines, across \pathref{KA/repr\_rel.v} and
\pathref{KA/bounded\_output.v}, proving this construction correct for
\identref{mm2\_R} specifically, and point to the artifact instead,
since it is \identref{mm2\_R\_soundness} and
\identref{mm2\_R\_completeness}'s \emph{use} of the resulting witness,
not its construction, that the rest of the proof chain
(Section~\ref{sec:casechain}) needs.

\subsection{Bridging \texorpdfstring{$T_{\mathsf L}$}{T\_L} to the Encoding's Convention}
\label{sec:effinsep:tl}

This is where the case study needs the MM2-level machinery
Section~\ref{sec:concei} built: the encoding's own
soundness and completeness theorems (Section~\ref{sec:casechain}) are
stated purely in terms of raw MM2 reachability to the exact state
$(0,(0,0))$, not $\mathrm{MM2\_computable}$'s own weaker
halting-and-output-divisibility convention
(Section~\ref{sec:background:extraction}), so getting from
$R_{\mathsf L}$ (Section~\ref{sec:effinsep:tluniform}) to a
KA-term-level statement needs matching that stricter convention
exactly.

Composing $R_{\mathsf L}$ with Section~\ref{sec:effinsep:compiler}'s
five-stage chain gives a FRACTRAN
program computing $R_{\mathsf L}$ from the packed input $q_1 \cdot
\mathit{enc}\,2\,(c,x)$, the \emph{same} prime-power packing
convention $R_{\mathit{target}}$ itself
expects for its argument $y$: no input-side packing mismatch. The
only gap is on the output side: re-deriving the previous chain's
compiler with the stop position pinned,
\begin{lstlisting}
Lemma FRACTRAN_computable_to_MMA2_pinned {k} R :
  FRACTRAN_computable R (*@$\rightarrow$@*)
  (*@$\exists$@*) Q, (*@$\forall$@*) v m,
    R v m (*@$\leftrightarrow$@*) (*@$\exists$@*) b,
      (1, fractran_mma Q) // (1, ps 1 * enc 2 v, 0)
        (*@$\twoheadrightarrow$@*) (length (fractran_mma Q) + 1, (b, 0))
      (*@$\wedge$@*) divides (qs 1 ^ m) b (*@$\wedge$@*) ~ divides (qs 1 ^ (S m)) b,
\end{lstlisting}
gives a program that halts by running off its own end, at the known
position $\mathit{length}(Q)+1$. The encoding's own
convention is to halt \emph{exactly} at $(0,(0,0))$; closing that gap
needs only a fixed-constant divisibility test, realizable with the
library's \identref{mma\_mod\_cst} combinator: test whether the output
register is divisible by $q_1$, and on success drain the scratch
register and jump unconditionally to $0$, landing at exactly
$(0,(0,0))$; on failure, fall off the end into a state that is
automatically a stop state and automatically not $(0,(0,0))$. This
connects $R_{\mathsf L}$ all the way to the encoding's
own:
\begin{lstlisting}
Definition R_target (c y : nat) : Prop :=
  red_leq (progOf c) (1,(y,0)).
\end{lstlisting}
\begin{lstlisting}
Theorem R_TL_R_target_connection :
  (*@$\exists$@*) c, (*@$\forall$@*) v m, m (*@$\leq$@*) 1 (*@$\rightarrow$@*) R_TL v m (*@$\rightarrow$@*)
    (m = 1 (*@$\leftrightarrow$@*) R_target c (ps 1 * enc 2 v)).
\end{lstlisting}
restricted to $m \leq 1$ because that is all the sets built from
$R_{\mathsf L}$ ever need.

\subsection{The set \texorpdfstring{$K$}{K}, and establishing effective inseparability}
\label{sec:effinsep:k}

$R_{\mathit{target}}$ is a KA-term-level \emph{safety} statement, not a
termination witness: the encoding's own soundness
theorem only goes halts-at-$(0,(0,0))$ implies $\mathit{red\_leq}$,
deliberately with no converse (a converse would make
$R_{\mathit{target}}$ decidable, contradicting the whole result). So
$K$ cannot be defined as ``the superset of $A_0^{\mathsf L}$ that
$R_{\mathit{target}}$ picks out'' directly, since that would not
obviously be enumerable; instead \identref{R\_TL\_R\_target\_connection}
(Section~\ref{sec:effinsep:tl}) lets $A_0^{\mathsf L}$
(Section~\ref{sec:keyideas}, already known enumerable) transport
straight across to $K$, using $R_{\mathit{target}}$'s easy direction
alone, with no native MM2-level evaluator needed.
With that in hand,
\[
  K(z) \triangleq R_{\mathit{target}}\,c\,(q_1 \cdot \mathit{enc}\,2\,(z))
\]
for the fixed $c$ \identref{R\_TL\_R\_target\_connection} supplies, is an instance of
$\mathit{red\_lb}\,s_1 \sqsubseteq \mathit{red\_ub}$ itself, not a
proxy for it, and shares its domain $z = \langle i,j \rangle$ with
$B_1^{\mathsf L}$ (Section~\ref{sec:keyideas}): both are, ultimately,
statements about $T_{\mathsf L}\ i\
j$'s eventual output. Sharing a domain is what lets the folklore result
that disjoint supersets of \ei sets are also \ei~\cite{kuznetsov_complexity_2023} apply
twice without any new machinery: once, in the earlier
$\mathsf L$-level race-construction work that produced
$A_0^{\mathsf L}, B_1^{\mathsf L}$ from the base race construction, and
a second time, here, giving $K$ and $B_1^{\mathsf L}$ themselves as an \ei
pair, disjoint with an explicit witness function, though not yet known
enumerable.

Upgrading to \identref{eff\_insep\_shape}'s fully bundled notion
(which requires $K$ enumerable) needs no new computability argument:
the encoding's carrier monoid is a finite-alphabet
free-monoid product with decidable equality, and
\pathref{KA/enumerable.v} already proves,
generically, that $\sqsubseteq$ on $\mathit{ka\_term}\,T$ is enumerable
whenever $T$'s own $\equiv$ is, via a reified, sound-and-complete
syntactic derivation system over the twelve pre-KA axiom schemes with
computable proof search, precisely the ``upper bound follows from a
finitary axiomatization'' argument Kuznetsov's completeness proof
invokes informally. Instantiating it for that carrier gives
$K$ enumerable, and with it the fully bundled \ei pair.
$K$ is still built over the same machine-specific
alphabet $mm\_sym\ Q$ at this point, one alphabet per program $Q$,
rather than AAZG's single canonical alphabet;
Section~\ref{sec:chain:binary} closes that gap once the completeness
result below is also in hand.

\subsection{\texorpdfstring{$\Sigma^0_1$}{Sigma\^{}0\_1}-completeness, applying the interface}
\label{sec:effinsep:completeness}

With $K$'s \identref{eff\_insep\_shape} witness in hand
(Section~\ref{sec:effinsep:k}), Section~\ref{sec:interface:package}'s
packaged interface applies directly, unmodified, giving both creativity
and $\Sigma^0_1$-completeness of $K$ conditional on exactly the
interface's own two named hypotheses:
\begin{lstlisting}
Theorem K_creative : CT_L (*@$\rightarrow$@*) MP (*@$\rightarrow$@*)
  (*@$\exists$@*) c : nat, creative (K c).
Theorem K_m_complete : CT_L (*@$\rightarrow$@*) MP (*@$\rightarrow$@*)
  (*@$\exists$@*) c : nat, m-complete (K c).
\end{lstlisting}
This is the same strengthening Kuznetsov proves, by a different route,
for a related (full Kleene algebra) theory. No further
computability-theoretic argument is needed: $\mathit{CT}_{\mathsf L}$
and $\mathit{MP}$ are the \emph{only} two hypotheses anywhere in this
development beyond \rocq's kernel, both already accounted for by the interface itself
rather than by anything specific to $K$, MM2, or Kleene algebra.
\ei of $K$'s underlying pair, and $K$'s
enumerability, remain unconditional.

\subsection{The padding trick}
\label{sec:cka:padding}

The key representability lemma this development relies on, that
bounded-output finite-state terms yield representable relations,
requires the underlying language to be \emph{prefix-free}. Proving
prefix-freeness of the configuration language directly would
require reasoning about the pairwise distinctness of the symbols
\identref{mm\_a}, \identref{mm\_b}, and \identref{mm\_q~q} together with the
structure of configuration words, the kind of low-level
combinatorial argument proof assistants make tedious. Instead, our
formalization works with \emph{padded} languages and relations
throughout: every word is extended with a sentinel terminator
(wrapping the original alphabet in \identref{Some} and appending one
\identref{None}). The padded language \identref{pad\_lang~L} is
automatically prefix-free, since every word in it ends with the unique
symbol \identref{None}; this is proved once, as
\identref{prefix\_free\_pad\_lang}, and used via a wrapper
\identref{bounded\_output\_repr\_rel'} that upgrades it to need no
prefix-freeness hypothesis at all. The soundness and completeness
theorems described next (Section~\ref{sec:casechain}) are then stated and
proved entirely over padded terms, connecting back to the unpadded MM2
step relation only at the end.

\subsection{Proof Chain}
\label{sec:casechain}

Putting the pieces together, the full undecidability argument follows
one chain of equivalences and implications, read right to left in the
direction \emph{used}, and left to right in the direction the informal
proof narrates:
\[
  \begin{array}{c}
    \underbrace{\text{pre-KA inequality } K(z)}_{\text{\S\ref{sec:cka:worked}, encoding}} \\[5pt]
    \Longleftarrow \\[5pt]
    \underbrace{\text{MM2 reachability to } (0,(0,0))}_{\text{\identref{mm2\_R\_completeness}}} \\[5pt]
    \Longleftarrow \\[5pt]
    \underbrace{T_{\mathsf L}\ i\ j\ \!\downarrow\!\ 1}_{\text{\S\ref{sec:effinsep:tl}}}
  \end{array}
\]
The top implication is the encoding's own completeness theorem, \identref{mm2\_R\_completeness} here,
\begin{lstlisting}
Lemma mm2_R_completeness s1 :
  rtc (mm2_step P) s1 (0,(0,0)) (*@$\rightarrow$@*)
  red_lb s1 (*@$\sqsubseteq$@*) red_ub.
\end{lstlisting}
(its converse, the encoding's soundness theorem \identref{mm2\_R\_soundness}, is what makes the
splice's failure branch in Section~\ref{sec:effinsep:tl} provably land
outside $K$, rather than merely being expected to) which the \ei work described in Sections~\ref{sec:concei} and~\ref{sec:casestudy} did not need
to touch: it is admit-free as part of this project's own algebraic
encoding (Section~\ref{sec:cka:worked}), and it is what
lets Section~\ref{sec:effinsep:tl}'s machine-relative construction,
about the encoding's own raw MM2 calling convention,
transfer directly onto
the pre-KA inequality, with no re-encoding step in between.

Undecidability of $K$ (\identref{K\_undecidable}) costs the same two hypotheses as
$\Sigma^0_1$-completeness of $K$ (Section~\ref{sec:effinsep:completeness}):
turning a hypothetical decision procedure into an
actual $\mathsf L$-numbering index needs $\mathit{CT}_{\mathsf L}$, and
the creative-set route both results share needs $\mathit{MP}$. Both
results, so far, are about $K$'s machine-specific alphabet.
Section~\ref{sec:chain:binary}
below transports them to the matching undecidability and completeness
results over the canonical alphabet, the same way AAZG derive their
canonical-alphabet undecidability result from their own
soundness, completeness, and effective-inseparability theorems.

This chain was tractable to mechanize largely because it could be
assembled out of three independently maintained libraries (this
project's own KA development, the undecidability library, and the
computability library) rather than a bespoke two-counter-machine
simulator built from scratch. Most mechanized undecidability results
built on general undecidability libraries target a foundational object
directly~\cite{forster_certified_2019}; this development is among the
first to target an applied equational theory instead.

\subsection{The Canonical Alphabet, in Full}
\label{sec:chain:binary}

So far, $K$ is built over the encoding's own alphabet $mm\_sym\ Q$, one
alphabet per program $Q$, but AAZG's undecidability and
completeness results are stated over a single, fixed, canonical two-symbol
alphabet $\Sigma \triangleq \{0,1\}$ (Section~\ref{sec:background:preka}),
independent of any particular machine. Closing this gap needs encoding
each symbol of $mm\_sym\ Q$ as a fixed-length string over $\Sigma$,
lifting that encoding to a morphism on the free term algebra
(Section~\ref{sec:background:preka}), and transporting $K$'s undecidability and
completeness along it. A morphism of pre-Kleene algebras gives
order-\emph{preservation} for free; the hard direction is
order-\emph{reflection}, the converse, which injectivity of the
encoding does not supply automatically, and which transporting $K$'s
already-assembled representable relation directly cannot make up
either, for the same missing-star-monotonicity reason
Section~\ref{sec:chain:tcb} details. The route that works instead
transports the four ingredients
\identref{bounded\_output\_repr\_rel'} (Section~\ref{sec:cka:worked}) needs to
build a representable relation from scratch: each is a property of a
single term rather than an inequality, so each needs only
order-preservation, not reflection. Handing the transported
ingredients to \identref{bounded\_output\_repr\_rel'} at the encoded alphabet builds a fresh
representable relation directly; re-running the encoding's soundness/completeness argument once more at the
encoded level then gives order-reflection for the specific inequality
that matters, mirroring how AAZG themselves prove their
undecidability result, verifying its specific left- and right-hand
terms case by case with the same apparatus rather than a generic
``injective encoding reflects order'' lemma.

The result, like $K$ itself, is characterized only for halting MM2
runs, via $R_{\mathit{target}}$. This is not load-bearing, for the same
reason it already wasn't for $K$ (Section~\ref{sec:chain:tcb}).
Generalizing the
connection-to-effective-inseparability argument, the
enumerability-via-finitary-axiomatization argument
\pathref{KA/enumerable.v} provides, and the
many-one-completeness argument over an abstract predicate and
carrier monoid, rather than re-deriving each at the encoded alphabet from
scratch, then gives the final theorem:
\begin{lstlisting}
Theorem KA_ineq_bin_m_complete :
  CT_L (*@$\rightarrow$@*) MP (*@$\rightarrow$@*) m-complete KA_ineq_bin.
\end{lstlisting}
which gives $\Sigma^0_1$-completeness of the full KA-term inequality
relation \identref{KA\_ineq\_bin} over the encoded, canonical two-symbol
alphabet; \identref{KA\_ineq\_bin\_undecidable} closes the matching
undecidability statement. Together these are
the $\Sigma^0_1$-completeness and undecidability results, in full, not a
machine-specific analogue. Unlike \identref{KA\_ineq} (a family of
relations, one per machine $c$), \identref{KA\_ineq\_bin} quantifies over
no machine: its carrier is the single, fixed algebra built from
$\Sigma$ once, and $c$ appears only inside the existential witness the
proof of \identref{KA\_ineq\_bin\_m\_complete} constructs, never in the
statement itself, matching how AAZG state
undecidability of $T_\Sigma$/$K_\Sigma$/$L_\Sigma$ once, not once per
machine.

\section{Related Work and Conclusion}
\label{sec:conclusion}

\subsection{Related Work}
\label{sec:relwork}

\paragraph{Mechanized and applied Kleene algebra.} Braibant and
Pous~\cite{braibant_deciding_2012,braibant_efficient_2010} and
Pous~\cite{pous_kleene_2013} give reflexive \rocq{} tactics deciding the
equational theory of Kleene algebra and Kleene algebra with tests,
respectively, via certified finite-automaton constructions;
NetKAT~\cite{anderson_netkat_2014} and its descendants
(Frenetic~\cite{foster_frenetic_2011}, the StacKAT~\cite{jacobs_stackat_2025}
verifier) similarly use Kleene algebra with tests as a certified
specification language for network data planes. All of this stays on
the \emph{decidable} side of the KA landscape; ours is, in a sense,
dual, certifying \emph{undecidability} of a related theory obtained by
adding commutativity hypotheses, for the same induction-axiom reason
discussed in Section~\ref{sec:background:preka}. None of it adds a
commutativity hypothesis in our sense; our result suggests such an
addition needs real care, since even one commuting pair of atomic
actions already undermines the automatic verification these tools
depend on.
Additionally, to maintain purity of our result, not making use of the induction axioms present in existing KA formalizations, we rebuilt the algebraic hierarchy from the ground up, leaving out the induction axioms so they did not sneak into any of the proof structure.

\paragraph{Kozen \& Kuznetsov's independent results.}
Kozen's own $\Pi^0_1$-completeness proof~\cite{kozen_complexity_2002} for the $*$-continuous-restricted case is an ordinary reduction from Post's Correspondence Problem, not a diagonalization argument, and applies only to $*$-continuous Kleene algebras, where the induced Horn-formula problem happens to collapse to a $\Pi^0_1$ shape because commutativity conditions are length-preserving.

Kuznetsov~\cite{kuznetsov_complexity_2023} independently proved
undecidability, in fact $\Sigma^0_1$-completeness, of reasoning from
commutativity conditions over full Kleene algebra, resolving a gap
left open in Kozen's original complexity
table~\cite{kozen_complexity_2002}. That result targets full KA rather
than pre-KA and is not mechanized; our own $\Sigma^0_1$-completeness
result (Section~\ref{sec:effinsep:completeness}) matches its strength
for a related but distinct theory, mechanized and conditional on two
named hypotheses rather than assumed classically throughout.

\paragraph{Forster's libraries.} Our development is a direct client of
the undecidability library~\cite{forster_library_2020} and the
computability library~\cite{forster_computability_2021}; to the
authors' knowledge, that thesis is also the closest prior work to
ours, formalizing several classical results adjacent to \ei (Rice's
theorem, the differently named Myhill isomorphism theorem, Post's
simple and hypersimple predicates, Section~\ref{sec:background:synthetic})
but none touching creativity,
\ei, or the $\Sigma^0_1$-completeness consequence the Myhill/Smullyan
chain gives, the gap this paper closes (Section~\ref{sec:absei}). Forster and
Larchey-Wendling's certified undecidability of intuitionistic linear
logic~\cite{forster_certified_2019}, built over binary stack and
Minsky machines, is a CPP precedent for the kind of machine-relative
reduction chain we reuse, though targeting a foundational logic rather
than an applied equational theory.
Dudenhefner's certified decision procedures for two-counter
machines~\cite{dudenhefner_certified_2022} sit at the opposite end:
that work identifies which restricted CM2 variants (in particular,
\emph{reversible} CM2) admit certified decision procedures, while our
reduction relies on undecidability of the standard, unrestricted
model.

\subsection{Trusted Base and Limitations}
\label{sec:chain:tcb}

$K$'s underlying effective-inseparability pair is axiom-free: its trusted base is exactly the kernel's
type-checker, nothing else. The canonical-alphabet undecidability and
completeness results (Section~\ref{sec:chain:binary}) are each
conditional on exactly two named hypotheses, $\mathit{CT}_{\mathsf L}$
and $\mathit{MP}$, both standard, independently motivated principles
in synthetic computability rather than assumptions specific to this
development, and neither is smuggled in anywhere else;
Section~\ref{sec:casechain} explains why the undecidability result
costs the same two hypotheses the completeness result does, despite
looking at first like it should come for free. One point is
worth being precise about: Sections~\ref{sec:concei} and~\ref{sec:casestudy}'s
repeated talk of ``$\mathsf L$-extraction'' does \emph{not} refer to
Rocq's ordinary, externally-trusted extraction to OCaml/Haskell, but to
\identref{computable} (Section~\ref{sec:background:extraction}), which
packages a literal $\mathsf L$-term with a Rocq-checked correctness
proof; \identref{extract} only automates \emph{constructing} that
pair, every output re-verified by the kernel like any other proof
term, and nothing here ever leaves Rocq.

The development depends, as every use of MM2 in the literature does, on
MM2 being a faithful model of two-counter machines in the informal
sense the undecidability literature intends. Two further limitations:
first, the correspondence between AAZG's~\cite{azevedo_de_amorim_kleene_2025} Definitions~11--13 and our
\identref{encode\_instr}/\identref{transition\_rel} (Section~\ref{sec:cka:worked})
is argued informally, by matching structure side by side, since that
source is not itself a Rocq artifact, the same residual translation gap
every formalization of an on-paper theorem has. Second, our \ei
result targets $K$, built directly on
the encoding's own raw calling convention
(Section~\ref{sec:effinsep:tl}) rather than a higher-level notion of
``program input'', at the cost of stating the undecidable predicate at
the same low level the rest of the development works at.

Two further facts, both traced to the same root cause, remain
open rather than merely inconvenient. Star-monotonicity ($x \sqsubseteq y
\Rightarrow x^* \sqsubseteq y^*$) is not derivable from the pre-Kleene
algebra axioms (Section~\ref{sec:background:preka}), by design:
\identref{PreKAMixin} postulates only the one-directional unfold
$x^* = 1 + x \cdot x^*$, never a right-unfold or a monotonicity law,
precisely so that no appeal to induction on $*$ is smuggled in
anywhere; this is why Section~\ref{sec:chain:binary} transports
\identref{bounded\_output\_repr\_rel'}'s four ingredients across the
canonical-alphabet encoding rather than an already-assembled
representable relation, each ingredient needing only order-preservation
rather than the reflection star-monotonicity would supply. A closely
related question, whether $\mathit{red\_leq}$ can be characterized
uniformly for MM2 runs that never halt, is for the same reason currently
open: the only machinery available for the relevant
$\mathit{Unit}(x)\cdot\mathit{star}(e) \sqsubseteq Z$-shaped facts needs
an explicit finite halting witness, which a divergent run does not
supply. Neither gap is load-bearing here: $K$ and
$\mathit{KA\_ineq\_bin}$ are built entirely from halting MM2 runs, via
$R_{\mathit{target}}$/$\mathit{red\_leq}$
(Section~\ref{sec:effinsep:k}), mirroring how AAZG's own target sets
and superset-transport argument are likewise defined and needed only
over halting computations, so both theorems
below go through without either gap closed. We flag both explicitly,
rather than leaving them implicit in the restriction to halting runs,
since resolving either would need a star-induction principle
this development's pre-Kleene algebra deliberately omits.

\subsection{Conclusion}
\label{sec:conclusion:summary}

Section~\ref{sec:intro} lists our contributions in full; in brief, we
have presented a reusable Rocq interface for proof by \ei, formalized
constructively over an arbitrary numbering, together with a companion
recipe for reaching new target models, contributed to both the
computability library and the undecidability library. As a case study
demonstrating the interface's reach, we applied it to a recently
proven, substantial result outside computability theory:
undecidability, and conditional $\Sigma^0_1$-completeness, of
pre-Kleene algebra with commutativity conditions, routing around a
real obstruction in two-register machines (Section~\ref{sec:keyideas})
by realizing the diagonal witness as a single $\mathsf L$-term
instead. As Section~\ref{sec:relwork} details, this is, to our
knowledge, the first mechanization of \ei in any proof assistant, and,
combined with the KA case study, the first mechanized proof of
undecidability for a Kleene-algebra-with-commutativity equational
theory.

The technique remains active elsewhere. Kuznetsov's undecidability
result for action logic~\cite{kuznetsov_action_2021} and the
recent semiring-with-fixed-points results of Das, De, and
Kuznetsov~\cite{das_undecidability_2025} build \ei pairs in algebraic
settings close enough to this one that our interface should transfer
with little new machinery. Recent structural work on effectively
inseparable pre-lattices~\cite{andrews_effective_2019} and on \ei's role
in meta-mathematics~\cite{cheng_effective_2023,cheng_there_2023,kurahashi_pour-s_2023}
is a natural next target for the interface's abstract side.

We see the case study as evidence that the interface's reach is real:
a new applied equational-theory result need not re-derive machine
universality or its own diagonalization argument, given a fixed
calling convention and an \ei witness.

\section*{Code Availability}

The Rocq development described in this paper is publicly available at
\url{https://github.com/jstrattonsmith/commutative-kleene-algebra}. This paper
describes commit \texttt{ce1b802e17a2}:
\url{https://github.com/jstrattonsmith/commutative-kleene-algebra/tree/ce1b802e17a2d40921ac40a893a9f09a991cace6}.
The \texttt{flake.lock} file at that commit pins the revisions of its two
library dependencies:
\begin{itemize}
\item \pathref{coq-library-undecidability}, built from the fork at
  \url{https://github.com/jstrattonsmith/coq-library-undecidability}
  (branch \texttt{enable-L-nix-9.0}, commit \texttt{c2c747cc45df});
\item \pathref{coq-synthetic-computability}, from
  \url{https://github.com/arthuraa/coq-synthetic-computability}
  (commit \texttt{4c57d316d4ad}).
\end{itemize}

\printbibliography

\clearpage
\appendix

\section{Identifier Locations}
\label{app:identifiers}

Every name the body of this paper tags this way (\identref{example})
identifies a
Lemma, Theorem, Definition, Class, Record, Structure, or Instance in
one of the two contributed repositories (\pathref{coq-synthetic-computability},
\pathref{coq-library-undecidability}) or this project's own
\pathref{KA/}/\pathref{CKAUndec/} development. Table~\ref{tab:identifiers}
lists, by file, every symbol cited by name in the body, both files and
symbols sorted lexicographically.

\begin{center}
\footnotesize
\captionof{table}{Every file this paper cites a symbol from, with the symbols cited from it, both sorted lexicographically.}
\label{tab:identifiers}
\begin{flushleft}
\textbf{\pathref{Axioms/CT.v}}: \identref{SMN\_for}\\[3pt]
\textbf{\pathref{Axioms/EA.v}}: \identref{EA}\\[3pt]
\textbf{\pathref{CKAUndec/BinaryAlphabetMComplete.v}}: \identref{KA\_ineq\_bin}, \identref{KA\_ineq\_bin\_m\_complete}, \identref{KA\_ineq\_bin\_undecidable}\\[3pt]
\textbf{\pathref{CKAUndec/Encoding.v}}: \identref{encode\_instr}, \identref{mm2\_R}, \identref{mm2\_R\_completeness}, \identref{mm2\_R\_soundness}, \identref{mm\_a}, \identref{mm\_b}, \identref{mm\_q}, \identref{mm\_sym}, \identref{R\_target}, \identref{R\_TL\_R\_target\_connection}, \identref{repr\_rel\_mm2\_R}, \identref{star\_d}, \identref{sym\_l}, \identref{sym\_r}, \identref{transition\_rel}\\[3pt]
\textbf{\pathref{CKAUndec/KEnumerable.v}}: \identref{KA\_ineq}\\[3pt]
\textbf{\pathref{CKAUndec/KMComplete.v}}: \identref{K\_undecidable}\\[3pt]
\textbf{\pathref{FRACTRAN/FRACTRAN.v}}: \identref{FRACTRAN\_computable}\\[3pt]
\textbf{\pathref{KA/algebra.v}}: \identref{MonoidMixin}, \identref{MonoidMorphism}, \identref{SemiLatticeMixin}, \identref{SemiLatticeMorphism}, \identref{setoid}\\[3pt]
\textbf{\pathref{KA/bounded\_output.v}}: \identref{bounded\_output\_repr\_rel'}, \identref{prefix\_free\_pad\_lang}\\[3pt]
\textbf{\pathref{KA/pre\_ka.v}}: \identref{ka\_term}, \identref{ka\_term\_inj1}, \identref{ka\_term\_inj2}, \identref{ka\_term\_proj1}, \identref{ka\_term\_proj2}, \identref{PreKAMixin}\\[3pt]
\textbf{\pathref{KA/repr\_rel.v}}: \identref{pad\_lang}, \identref{repr\_rel}\\[3pt]
\textbf{\pathref{L/L.v}}: \identref{L\_computable\_closed}\\[3pt]
\textbf{\pathref{L/Tactics/Computable.v}}: \identref{computable}, \identref{ext}, \identref{TT}, \identref{ty}\\[3pt]
\textbf{\pathref{L/Tactics/Extract.v}}: \identref{extract}\\[3pt]
\textbf{\pathref{MinskyMachines/MM2.v}}: \identref{MinskyMachines.MM2}, \identref{mm2\_step}\\[3pt]
\textbf{\pathref{MinskyMachines/MMA/mma\_utils.v}}: \identref{mma\_mod\_cst}\\[3pt]
\textbf{\pathref{MinskyMachines/Reductions/FRACTRAN\_computable\_to\_MM2\_computable.v}}: \identref{fractran\_computable\_to\_mma2\_computable}, \identref{MM2\_computable}, \identref{mma2\_computable\_to\_mm2\_computable}, \identref{not\_div}\\[3pt]
\textbf{\pathref{MinskyMachines/Util/MM2\_simulator.v}}: \identref{progOf}\\[3pt]
\textbf{\pathref{Models/CT.v}}: \identref{CT\_L}\\[3pt]
\textbf{\pathref{Models/EA\_L.v}}: \identref{EA\_L}\\[3pt]
\textbf{\pathref{Models/EffectiveInseparability\_L.v}}: \identref{raceBitOn}, \identref{raceVal\_L}, \identref{winnerBitOn}\\[3pt]
\textbf{\pathref{Models/T\_L\_Uniform.v}}: \identref{L\_computable\_closed\_R\_TL}\\[3pt]
\textbf{\pathref{ReducibilityDegrees/EffectiveInseparability.v}}: \identref{eff\_insep}, \identref{eff\_insep\_to\_creative}\\[3pt]
\textbf{\pathref{ReducibilityDegrees/EffectiveInseparabilityGeneric.v}}: \identref{eff\_insep\_shape}, \identref{eff\_insep\_shape\_symmetric}\\[3pt]
\textbf{\pathref{ReducibilityDegrees/simple.v}}: \identref{creative}, \identref{creative\_to\_m\_complete}, \identref{m\_complete\_to\_creative}, \identref{productive}
\end{flushleft}
\end{center}

\section{Generative AI Usage Disclosure}
\label{app:ai}
This work was performed in part making use of Claude Code. The primary role played by Claude Code was in testing out low-level machine program constructions for both \identref{MM2} and \identref{L} while attempting to recreate the effective inseparability argument directly at the \identref{MM2} level instead of the route we ended up going. This allowed us to automatically fill in proofs that were not conceptually very deep but were tedious to fill in such as: composing the existing L-to-MM2 model-equivalence chain end-to-end for the race relation, proving the race term's extraction closed and correct, and exhaustively checking every MM2 instruction combinator for a non-destructive register read while confirming the register-count obstruction.

This looked like human-guided interactive sessions testing out different approaches to encoding the input value to the race term and landed us on having to take a different approach than write direct \identref{MM2} programs. Ultimately, this made for a clearer proof outline and reusable template for other problems that rely on different base computation models.

Outside of this effort, Claude Code was used for disambiguating notational/typeclass search issues that were just bugs of making use of such large libraries of code with different idioms established amongst the author's original pre-KA formalization and the computability libraries.

Beyond this, Claude Code was used for restructuring the codebase once we had settled the final results. This saved a huge amount of time in redistributing files and code that lived in the author's bespoke library to the two extant computability libraries while ensuring that the proof chain remained unbroken and everything that could be pushed upstream was put in the correct location.

\clearpage
\section{Full Per-File Line Count}
\label{app:stats}

\begin{center}
\footnotesize
\captionof{table}{Lines of Rocq per file, by layer and by repository:
  \pathref{KA/}, \pathref{CKAUndec/}
  are this project's own; the remaining two groups are new code contributed to
  the sibling \pathref{coq-library-undecidability} and \pathref{coq-synthetic-computability}
  projects respectively.}
\label{tab:stats:full}
\begin{tabular}{@{}lr@{}}
\toprule
File & Lines \\
\midrule
\multicolumn{2}{@{}l}{\emph{Algebraic / machine encoding (\S\ref{sec:background:preka}, \S\ref{sec:casestudy})}} \\
\pathref{KA/utils.v}           & 289 \\
\pathref{KA/algebra.v}         & 903 \\
\pathref{KA/pre\_ka.v}         & 907 \\
\pathref{KA/enumerable.v}      & 371 \\
\pathref{KA/lang.v}            & 409 \\
\pathref{KA/automata.v}        & 1087 \\
\pathref{KA/repr\_rel.v}       & 864 \\
\pathref{KA/BinaryAlphabetTransport.v} & 162 \\
\pathref{KA/bounded\_output.v} & 827 \\
\pathref{KA/BoundedOutputTransport.v} & 263 \\
\pathref{CKAUndec/Encoding.v}  & 1365 \\
\emph{subtotal}               & \emph{7447} \\
\addlinespace
\multicolumn{2}{@{}l}{\emph{Effective inseparability, this project's own (\S\ref{sec:concei}, \S\ref{sec:casestudy})}} \\
\pathref{CKAUndec/Glue/RtcBridge.v}                  & 26 \\
\pathref{CKAUndec/Glue/TLToRTarget.v}     & 134 \\
\pathref{CKAUndec/K.v}                               & 99 \\
\pathref{CKAUndec/KEnumerable.v}                     & 111 \\
\pathref{CKAUndec/KMComplete.v}                      & 143 \\
\emph{subtotal}                                     & \emph{513} \\
\addlinespace
\multicolumn{2}{@{}l}{\emph{New files, \pathref{coq-library-undecidability} (\S\ref{sec:concei})}} \\
\pathref{MinskyMachines/Util/MM2\_stepper.v}                        & 95 \\
\pathref{MinskyMachines/Util/MM2\_simulator.v}                      & 289 \\
\pathref{MinskyMachines/Util/MM2\_embed\_nat.v}                     & 33 \\
\pathref{MinskyMachines/Reductions/FRACTRAN\_computable\_to\_MM2\_computable.v} & 192 \\
\pathref{MinskyMachines/Reductions/MM2\_Splice.v}                   & 287 \\
\emph{subtotal}                                     & \emph{896} \\
\addlinespace
\multicolumn{2}{@{}l}{\emph{New files, \pathref{coq-synthetic-computability} (\S\ref{sec:absei}, \S\ref{sec:concei})}} \\
\pathref{Basic/Recursion.v}                          & 140 \\
\pathref{Models/EffectiveInseparability\_L.v}        & 412 \\
\pathref{Models/T\_L\_Extract.v}                     & 125 \\
\pathref{Models/T\_L\_Uniform.v}                     & 319 \\
\pathref{Models/EA\_L.v}                             & 100 \\
\pathref{Models/EA\_L\_Myhill.v}                     & 85 \\
\pathref{Models/T\_L\_Bridge.v}                      & 119 \\
\pathref{ReducibilityDegrees/EffectiveInseparability.v} & 101 \\
\pathref{ReducibilityDegrees/EffectiveInseparabilityGeneric.v} & 235 \\
\pathref{ReducibilityDegrees/EffectiveInseparabilityTransport.v} & 42 \\
\pathref{ReducibilityDegrees/EffectiveInseparabilityCore.v} & 46 \\
\emph{subtotal}                                     & \emph{1724} \\
\addlinespace
\multicolumn{2}{@{}l}{\emph{Canonical alphabet (\S\ref{sec:chain:binary})}} \\
\pathref{CKAUndec/BinaryAlphabet.v}                        & 352 \\
\pathref{CKAUndec/Glue/BinaryAlphabetConnection.v} & 126 \\
\pathref{CKAUndec/BinaryAlphabetMComplete.v}               & 264 \\
\emph{subtotal}                                           & \emph{742} \\
\midrule
\emph{total}                                          & \emph{11322} \\
\bottomrule
\end{tabular}
\end{center}

\end{document}